\documentclass[11pt]{article}

\usepackage[letterpaper,margin=1in]{geometry}
\usepackage[T1]{fontenc}
\usepackage{lmodern}
\usepackage{microtype}

\usepackage{xspace}
\usepackage{ifthen}
\usepackage{graphicx}
\usepackage{ragged2e}
\usepackage{array}
\usepackage{tabularx}
\usepackage{booktabs}
\usepackage[table]{xcolor}
\usepackage{authblk}

\usepackage[
    colorlinks=true,
    urlcolor=blue,
    linkcolor=blue,
    citecolor=blue
]{hyperref}
\usepackage{xurl}

\newcommand{\etal}[1][]{%
    \ifthenelse{\equal{#1}{}}%
    {\emph{et~al.}\xspace}%
    {\emph{et~al.}~\cite{#1}\xspace}%
}

\newcommand{\rev}[1]{#1}

\newcommand{\zp}[1]{}
\newcommand{\mv}[1]{}

\title{Towards LLM-Driven Automated Testing\\ of
small Uncrewed Aerial Systems}

\author[1]{Ankit Agrawal}
\author[2]{Bohan Zhang}
\author[3]{Michael Vierhauser}
\author[3]{Michael Prokop}
\author[3]{Lucas Griesser}

\affil[1]{Northeastern Illinois University, Chicago, IL, USA}
\affil[2]{Saint Louis University, Saint Louis, MO, USA}
\affil[3]{University of Innsbruck, Innsbruck, Austria}

\date{}

\begin{document}

\maketitle

% Assumes this file already contains:
% \begin{abstract} ... \end{abstract}

\begin{abstract}\begin{justify}

Autonomous small Uncrewed Aerial Systems (sUAS), or drones, are increasingly driven by complex AI components and deployed in safety-critical missions. Their behavior emerges from interactions among mission logic, flight controllers, onboard autonomy, vehicle configuration, and uncertain environments, making conventional validation, including simulation testing, difficult to apply systematically. \rev{To understand these challenges in practice, we conducted 14 online and 8 in-person semi-structured interviews with drone practitioners from academia and industry. The study identified three recurring gaps: weak traceability between requirements and test evidence, limitations in representing realistic operating conditions, and fragmented automation across the testing workflow.} Based on these findings, we frame simulation-based validation as a Software Engineering workflow rather than an isolated testing activity. \rev{Our primary contribution is a practitioner-informed architectural vision that combines specialized LLM agents, BDD-based specifications, and a shared organizational knowledge base to coordinate scenario generation, simulation execution, result interpretation, and traceability management. Early prototypes demonstrate the feasibility of selected scenario-generation and analytics capabilities, providing initial support for this architectural vision. Although this vision may apply to other safety-critical autonomous systems, its generalization beyond drones remains a direction for future research.}

\end{justify}
\end{abstract}


\medskip

% If accepted, you may add:
% \noindent\textit{Author-accepted manuscript.
% Accepted for publication in IEEE Software.}
% \medskip
%
% Add the applicable IEEE copyright notice on the first page,
% using the copyright year from your publishing agreement.
% Add the publication citation and DOI when available.

Small Uncrewed Aerial Systems (sUAS), commonly referred to as drones, are evolving from remotely piloted vehicles into software-intensive Cyber-Physical Systems (CPS). Their increasing autonomy enables drones to perform increasingly complex missions, including infrastructure inspection, agriculture, emergency response, and delivery of goods~\cite{emimi2023current}. However, this autonomy also makes safety and reliability increasingly dependent on software components responsible for perception, control, communication, and mission execution. These components must operate correctly under uncertain conditions, including wind gusts, degraded GPS, low visibility, and changing mission objectives.

%These characteristics make sUAS verification and validation difficult. Drone software must satisfy functional requirements, safety constraints, regulatory restrictions, and mission-specific objectives while interacting with heterogeneous hardware and the physical world. 
Traditional testing practices provide limited coverage of the large space of possible flight scenarios, environmental conditions, and vehicle configurations. At the same time, many operational assumptions and safety expectations remain informally documented in natural language, making them difficult to translate into executable tests, simulation scenarios, and validation evidence.

Simulation-based testing and hardware-in-the-loop testing have become important techniques for evaluating drone systems before deployment. \rev{A substantial body of research has advanced these techniques through increasingly capable simulators \cite{schmidt2022stellauav, khatiri2024simulation}, scenario-based testing methods, automated test generation, and analysis tools.} \rev{Despite these advances, a key remaining challenge is integrating these capabilities into a systematic and traceable testing workflow.} Developers must still decide which scenarios to test, translate them into simulator-specific artifacts, configure environments and system parameters, execute missions, inspect logs, and determine whether observed behavior satisfies the intended requirements. \rev{Prior research has automated important parts of this process, including simulation-based test generation near real UAV flights~\cite{khatiri2024simulation}, while broader research roadmaps have identified continuing challenges in integrating and automating simulation-based testing for autonomous systems \cite{birchler2025roadmap}. However, practitioners must still connect these activities and their resulting artifacts across heterogeneous tools and workflows.}

\textit{We argue that this gap reflects a broader software engineering problem: \textbf{simulation testing is often treated as an execution activity rather than a structured validation workflow}.} Requirements, scenarios, simulator configurations, mission plans, execution logs, and validation evidence are often managed as separate artifacts, limiting traceability, reproducibility, and testing scalability.

Through interviews with drone developers and practitioners, we examine how simulation is used in drone software testing and identify workflow challenges, including fragmented scenario design, weak requirements-to-test traceability, manual configuration, limited environmental realism, and difficult log interpretation. To address these challenges\rev{, we present a practitioner-informed architectural vision for knowledge-grounded, LLM-assisted simulation testing. In this vision, specialized LLM agents integrate BDD-based specifications and use a shared organizational knowledge base to connect requirements, scenarios, simulator configurations, mission artifacts, execution logs, and validation evidence within a systematic, traceable, and repeatable workflow.}

%We further discuss how Large Language Model (LLM) agents, grounded in organizational knowledge and supported by tool-based workflows, can help developers move from high-level testing objectives to executable scenarios, simulation configurations, and evidence-backed analysis.
 % We argue that such approaches can help transform simulation from a largely manual activity into a more systematic, scalable, and repeatable validation process for autonomous systems.

\section{Autonomous Drone Testing}\vspace{1em}
\label{sec:rel_work}

Testing autonomous CPS is a well-established research area spanning robotics, automotive systems, industrial automation, and drones. Prior work has investigated techniques such as fuzzing and metamorphic testing~\cite{wang2021robot}, and simulation-based validation \cite{li2023simulation}. 
However, compared with more mature CPS domains such as automotive systems, where scenario-based validation workflows are increasingly established, testing practices for autonomous drone systems remain comparatively fragmented and often tool-specific.
This gap is particularly challenging because modern drone systems have evolved from simple, manually piloted vehicles into complex software-intensive systems, combining software, embedded flight controllers, communication features, mission planning, and onboard autonomy, operating under uncertain environmental conditions.

\subsection{Scenario-Based Simulation Testing}

A substantial body of work has focused on scenario-based testing and automated test generation. Languages and standards such as Scenic \cite{fremont2019scenic} and OpenSCENARIO \cite{asamOpenScenario2022} enable systematic variation of actors, environments, and behaviors, while search-based testing, fuzzing, and metamorphic testing have been used to generate challenging scenarios, particularly for autonomous driving systems. 

Although standardized and broadly adopted end-to-end automation pipelines for drone testing remain limited, several testing approaches and supporting infrastructures have been proposed. Schmidt and Pretschner~\cite{schmidt2022stellauav} proposed StellaUAV for scenario-based testing of UAV applications in simulated environments. \rev{Khatiri~\etal~introduced Aerialist, a PX4-based UAV test bench that automates structured test definition, simulator and vehicle configuration, test execution, runtime monitoring, and post-flight analysis~\cite{khatiri2024simulation}. In our proposed architecture, Aerialist and similar frameworks can be positioned within the Drone Simulation \& Testing Infrastructure layer shown at the top of Figure~\ref{fig:agentic_sim_testing} and invoked by LLM agents as execution and analysis tools rather than being replaced by the agentic layer.}

Behavior-Driven Development (BDD) has been applied to CPS and robotics~\cite{nguyen2025automated}, and in our prior work, we have demonstrated its use for creating structured drone testing and simulation scenarios~\cite{vierhauser2024scenario}.
However, while BDD provides a human-readable representation of expected behavior, it still lacks many capabilities needed for automated execution of simulations and lacks the ability to express complex scenario properties. Additionally, creating ``good'', i.e., diverse and realistic BDD scenarios, remains a manual and time-consuming process that requires significant domain expertise covering both software and hardware aspects.

%%.. segway into LLMs (maybe 1-2 sentences leading to the next section)

\subsection{Application of LLMs in Software Testing}

LLMs have increasingly been applied to software testing tasks such as test-case generation, test repair, bug reproduction, debugging, and program comprehension \cite{wang2024software}. More recently, LLM agent-based approaches have extended these capabilities through retrieval, tool use, and multi-step reasoning, enabling support for more complex testing workflows \cite{zhu2025saflite}.

Despite this progress, many approaches focus on generating individual testing artifacts or employing agents to perform narrowly defined testing-related tasks. Little attention has been given to the underlying software engineering infrastructure supporting simulation-based testing workflows, connecting requirements, testing objectives, simulator configurations, execution results, telemetry, and validation evidence. This challenge is critical for drone systems, where failures arise from interactions among mission objectives, environmental conditions, vehicle configuration, flight-controller behavior, and telemetry data.% \cite{vierhauser2021hazard}. Without strong traceability and access to project-specific knowledge, agents are limited in their ability to reason across these interconnected artifacts and provide reliable support beyond isolated tasks.

Our work focuses on the broader workflow surrounding simulation-based drone testing. Rather than using LLMs solely for scenario generation, we envision agents that leverage software engineering artifacts throughout testing, connecting testing objectives, executable simulations, execution results, and validation evidence in a more traceable and automated manner.

\section{Challenges in Autonomous Drone Requirements Validation}\vspace{1em}

Simulation has become an essential tool for validating autonomous drone requirements, as large-scale field testing is costly, time-consuming, difficult to reproduce, and potentially unsafe. At the same time, validation is becoming more challenging as drone autonomy increasingly involves perception, planning, decision-making under uncertainty, environmental variation, and human interaction. As a result, validation activities must go beyond checking waypoints and trajectory following to assess system behavior in open, dynamic, and safety-critical environments~\cite{zhang2026advancing}.

To better understand how simulation testing is currently used in practice, we conducted a qualitative interview study with 22 distinct participants (cf.~Table~\ref{tab:participants}), involving 14 online interviews and 8 in-person individual sessions with researchers and industry practitioners working on drone autonomy, robotics, perception systems, simulation infrastructures, flight-log analysis, and human-autonomy interaction. \rev{We used a semi-structured protocol, with sessions lasting approximately 40 minutes.} \rev{The same core questions were used in both formats, with follow-up questions asked when appropriate.} Our goal was not to evaluate specific simulators or toolchains, but to identify recurring challenges and gaps in current simulation-based drone validation workflows. 
\rev{As part of the interviews, we asked a series of open-ended questions focusing on current validation practices, specific bottlenecks, evidence artifacts, and desired improvements.} \rev{We analyzed the interview data using an inductive thematic approach, without starting from predefined codes or themes. Two researchers reviewed the data, discussed recurring observations and their interpretations, and reached consensus on the final themes.} Across the interviews, three challenges emerged: (i) \emph{weak traceability between requirements and evidence}, (ii) \emph{fidelity limitations} that constrain validation, and (iii) \emph{fragmented automation} across the simulation workflow. 

In the following, we discuss these challenges and their implications for future research.

% \begin{table*}[t]
% \caption{Participant profile summary for completed technical interviews ($n=22$).}
% \label{tab:participant-profile}
% \centering
% \scriptsize
% \setlength{\tabcolsep}{4pt}
% \renewcommand{\arraystretch}{1.15}
% \begin{tabular}{p{0.21\textwidth}p{0.06\textwidth}p{0.36\textwidth}p{0.30\textwidth}}
% \hline
% Participant group & Count & Primary expertise & Perspective contributed to the study \\
% \hline
% Industry and practitioner engineers & 8 &
% Autonomy engineering, behavior testing, onboard autonomy, sUAV simulation, AI/ML, and software engineering. &
% Practical constraints in simulation-based validation, including setup effort, simulator integration, orchestration, HIL/SITL workflows, and CI/CD adoption. \\
% \hline
% Academic researchers and faculty & 10 &
% Robotics, cyber-physical systems, perception, rendering, runtime monitoring, flight-control configuration, and robot vision. &
% Research and validation concerns, including fidelity, scenario coverage, quantitative metrics, repeatability, and traceability across experiments. \\
% \hline
% Student and hybrid prototype builders & 4 &
% UAV, AR/VR, emergency-response, human-supervision, and HIL prototype development. &
% Mission-level and interaction concerns, including scenario variation, human-autonomy interaction, replay, and task-level performance metrics. \\
% \hline
% \end{tabular}
% \end{table*}
\begin{table*}[t]
\caption{Characteristics of interview participants ($N=22$).}
\label{tab:participants}
\centering
\footnotesize
\renewcommand{\arraystretch}{1.15}
\rowcolors{2}{gray!10}{white}
\begin{tabularx}{\textwidth}{p{0.15\textwidth}X}
\hline
\textbf{Characteristic} & \textbf{Representation in the participant sample} \\
\hline
Sector &
Academia only (10); industry only (8); academic and industry (3);
academic and government (1) \\

Roles &
Professors; doctoral and graduate researchers; drone developers;
and software, autonomy, simulation, testing, and AI/ML engineers \\

Sim and Tools &
PX4, ArduPilot, Parrot, ROS/ROS~2, MAVLink, Gazebo, AirSim,
Unity/Cesium, Unreal Engine, and Skydio Paraverse \\

Validation Experience &
Scenario development; SIL/HIL and field testing; CI/CD; runtime
monitoring; anomaly detection; flight-log analysis; and
human-autonomy evaluation \\
\hline
\end{tabularx}
\end{table*}

\subsection{\textbf{Challenge \#1}: Weak Traceability (C1)}

A central theme emerging from the interviews was the weak traceability between requirements and validation artifacts. Participants described workflows in which requirements, scenario definitions, simulator configurations, execution logs, metrics, and final validation judgments were all managed or interpreted independently. Consequently, even basic validation questions, such as ``Which requirement does the scenario evaluate?'', ``Which configuration was used?'', ``What evidence supports the result?'', ``What assumptions influenced the run?'' 
became difficult to answer.
One research engineer running large-scale PX4 and Gazebo simulations on high-performance computing infrastructure described spending months building custom orchestration tools for managing configuration sweeps, avoiding conflicts during parallel execution, and defining meaningful acceptance (pass/fail) criteria. Although the team successfully executed a large number of simulations, linking individual runs back to specific validation objectives and system requirements remained manual and difficult.

These findings suggest that running large numbers of simulations alone is not sufficient for effective requirements validation. Simulation outputs such as logs, plots, and metrics become useful as validation evidence only when explicitly linked to the underlying requirements, scenario assumptions, execution context, and expected behavior.

\subsection{\textbf{Challenge \#2}: Fidelity Limits  (C2)} %What Can Be Validated}

A second recurring theme focused on the simulation aspect and tooling, particularly fidelity. Several participants mentioned simulator shortcomings, for example, related to environmental conditions (weather, lighting, or terrain), inadequate sensor models, material properties, and dynamic agents. Additionally, modeling and simulating human behavior further constrains which scenarios can be validated in simulation, reducing fidelity in relation to real-world conditions. For perception-related requirements, factors such as object appearance, texture, lighting, camera pose, and sensor modeling were mentioned as critical for validation quality. In the context of field robotics, participants described the simulation-to-field transition as a persistent bottleneck because simulated environments often fail to capture the variability of real-world deployments.

These limitations directly affect autonomy requirements validation, as they are inherently conditional. A system must behave correctly under certain wind conditions (e.g., gusts), reduced visibility, sensor degradation, cluttered environments, traffic, or other deployment conditions.
If a simulator cannot adequately represent these conditions, the corresponding requirements cannot be rigorously validated.
These findings re-frame fidelity as a requirements problem. %If a simulator cannot represent the operational condition specified in a requirement, then the requirement cannot be rigorously validated within that simulation environment. 
Fidelity, therefore, determines not only the realism of a simulation but also which requirements can be evaluated with credible evidence.

\subsection{\textbf{Challenge \#3}: Fragmented Automation  (C3)}% Is Fragmented Across the Validation Workflow}

%The third major theme was not related to individual steps or tooling, but the process as a whole, particularly the growing complexity of automation in simulation-based validation workflows, and their fragmented nature.
The third major theme concerned the fragmented nature and complexity of simulation-based validation workflows. Unlike traditional software validation pipelines, where developers execute unit tests, integration tests, and CI/CD pipelines, simulation-based validation for autonomous drones typically involves coordinating heterogeneous components, including simulators, flight controllers, perception stacks, telemetry pipelines, environmental models, distributed computing infrastructure, and vendor-specific analysis tools. 

Most interview participants mentioned building custom scripts, launch tools, telemetry pipelines, dashboards, or proprietary orchestration layers to reduce manual effort. However, these solutions were typically tailored to a specific simulator, flight controller, project, or research objective. While they automated individual steps, they rarely formed a unified requirements-validation workflow. %This fragmentation was especially visible in setup and orchestration. 
Interviewees stated that before evaluating a requirement, they often needed to configure simulators, prepare environments, launch supporting services, select parameters, run scenarios, collect logs, and coordinate analysis scripts. Depending on the complexity, preparation could take anywhere from hours to days for a single validation cycle, with complex test-case development even taking weeks or months.

One participant described a workflow that combined unit tests, CI/CD pipelines, Gazebo-based behavioral tests, PX4/ArduPilot flight controllers, and containerized microservices. Although automation reduced setup effort, the desired improvement was the ability to trigger end-to-end simulation validation directly from code changes.
These findings suggest that the primary challenge is not the absence of automation, but rather its fragmentation. %and that automation often stops at the boundaries between tools.
Scenario generation, simulation execution, telemetry analysis, and reporting remain loosely connected, which limits their usefulness for systematic requirements validation.

%%% 1-2 sentence conclusion - what does this mean? What do we need?  -> segway into solution section

% \rev{Based on these findings, we derive three design requirements for the proposed architecture. Table~\ref{tab} maps each challenge identified through our interviews to its corresponding design requirement.}

% \input{tables/design-reqs}

% Participants working on LLM-based simulation automation, flight-log analysis, human-in-the-loop UAV supervision, and emergency-response drones described similar needs: repeatable scenario generation, synchronized telemetry, consistent metrics, and traceable reports. Some participants also emphasized regulatory or audit-facing use cases, where validation evidence must be explainable and reproducible.

%%% what might be nice, if we structure the 3 themes in a similar manner
%% 1: what did particpants tell us (maybe 1 specific example per theme)
%%%2 : whats the larger problem we identified? 
%%%%3:  whats needed to solve it
%%%%4: where additional research/support is needed (where we can pull in knowledge from other domains) - e.g. automotive.
%%% this should give us also the connection to the next section where we can show how we already try to rectify / address certain issues (e.g. using BDD, building a pipeline, using AI agents....)

\section{LLM-Agent-Assisted Drone Validation Ecosystem}\vspace{1em}

\begin{figure*}
    \centering
    \includegraphics[width=0.90\linewidth]{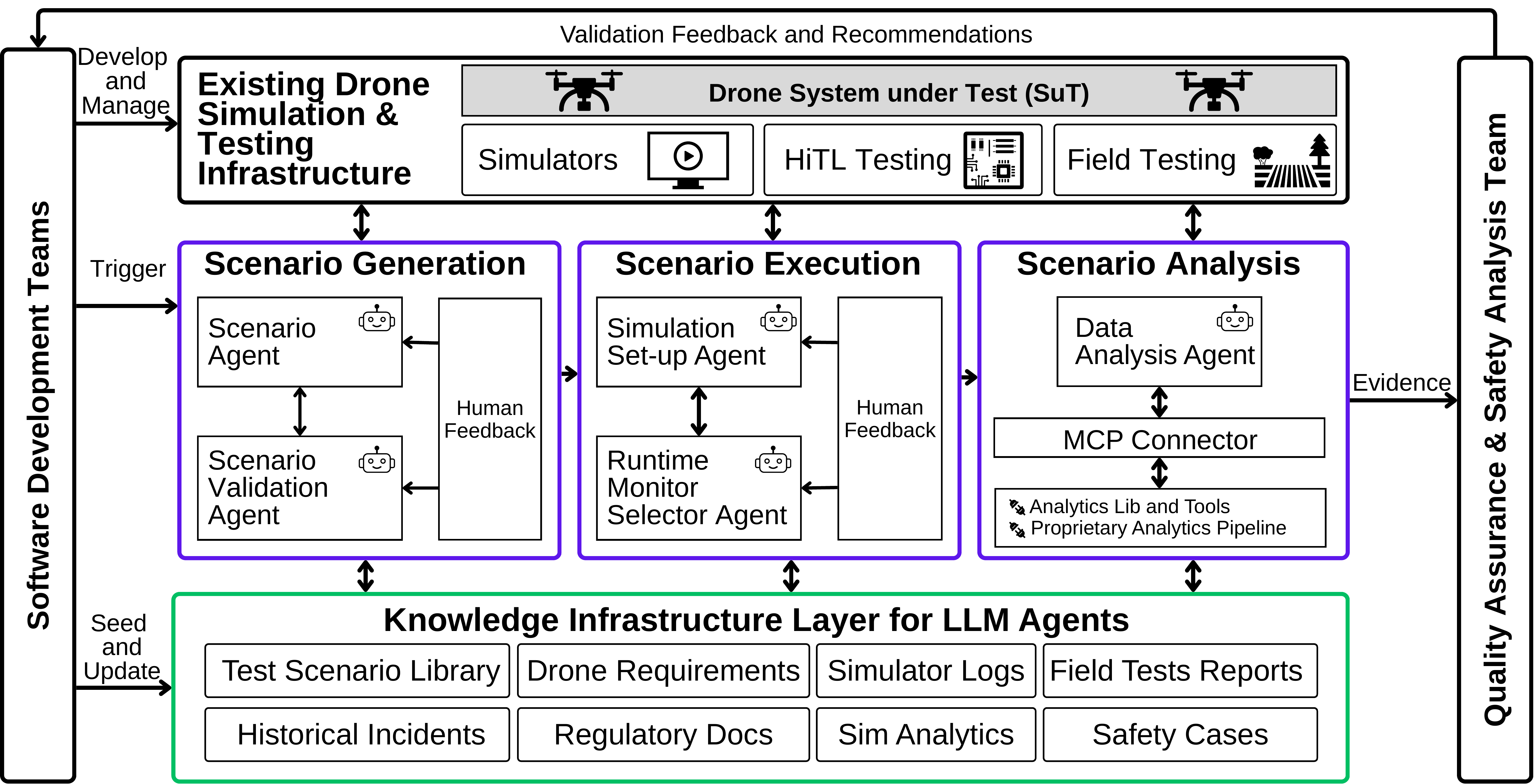}
    \caption{\rev{LLM-enabled testing lifecycle derived from the interview findings. The shared knowledge infrastructure and evidence links support traceability (C1); scenario, set-up, and runtime-selection activities support fidelity-aware test planning (C2); and the coordinated execution, monitoring, and analytics components reduce fragmented automation (C3). Human feedback remains part of scenario approval, test-environment selection, and evidence assessment.}}
    \label{fig:agentic_sim_testing}
    \vspace{-0.7em}
\end{figure*}

Our interviews suggest that a key challenge in drone simulation testing is the absence of an integrated knowledge infrastructure for validation. Participants repeatedly described workflows in which requirements, simulation scenarios, execution configurations, logs, and reports were treated as separate artifacts, making testing difficult to reproduce, limiting traceability, and ultimately hampering the ability to learn from prior simulation and field test activities. This suggests that improving individual tools alone is unlikely to solve the problem. Instead, an infrastructure that connects the diverse artifacts and facilitates traceable, evidence-driven testing workflows is needed.

Our prior work already explored drone testing workflows and retrieval-augmented, LLM-driven scenario generation for simulation and field testing~\cite{duvvuru2025llm}, demonstrating that historical incident data can ground the generation of realistic drone test scenarios. 
However, incident-driven generation addresses only one part of the validation problem. Organizations also need to constrain generated scenarios using their own requirements, safety cases, simulator capabilities, operational assumptions, and prior test evidence. We therefore extend this work toward an organizational knowledge infrastructure that supports scenario generation, simulation execution, and evidence analysis as connected validation activities. %This grounding is important for constraining the scenario-generation space and aligning tests with an organization's specific goals, risks, and evidence standards.

% In the following, we outline our vision and initial effort towards an automated, human-in-the-loop drone simulation-testing pipeline supported by such an organizational knowledge infrastructure.

We next outline our vision, supported by early prototypes, for a human-in-the-loop simulation-based drone testing pipeline, built upon an organizational knowledge infrastructure.

\subsection{Knowledge Infrastructure for LLM Agents}
\rev{The knowledge infrastructure is the principal architectural response to \textit{\textbf{C1}}, weak traceability, and serves as both a shared retrieval source and a provenance layer for the validation workflow.}
As illustrated in~Figure~\ref{fig:agentic_sim_testing}, it connects LLM agents to structured and unstructured validation artifacts~\cite{lewis2020retrieval}, including system requirements, hazard analyses, incident reports, simulation assets, execution logs, test scenarios, and validation reports. The knowledge base also establishes explicit links among requirements, scenarios, execution results, and supporting evidence, improving traceability and consistency across the validation process. \rev{Providing the agentic layer with access to organizational knowledge enables it to reason across diverse artifacts, generate targeted scenarios, and continuously enrich this knowledge based on testing outcomes.}

% For example, a requirement such as \emph{``the drone shall maintain safe separation from obstacles during autonomous navigation''} does not directly specify an executable simulation test. To create a meaningful validation scenario, the agent must determine how safe separation is defined, which operating conditions are relevant, what hazards motivate the test, and which metrics can be used to demonstrate compliance. Access to organizational knowledge enables the agent to reason across these artifacts and translate the requirement into a concrete, testable scenario. \rev{When the scenario is executed, its simulator configuration, runtime observations, analysis results, and validation results are linked back to the original requirement, creating a continuous requirement–scenario–run–evidence chain.}

A practical challenge is how such a knowledge infrastructure can be constructed and maintained. One possible approach is a hybrid architecture combining document repositories, vector databases, and knowledge graphs, enabling both semantic retrieval and explicit relationships among artifacts (e.g., requirement--hazard, hazard--scenario, scenario--simulation run, simulation run--evidence). Metadata schemas and ontologies can further standardize concepts such as vehicle types, operational environments, failure modes, performance metrics, and regulatory constraints. Existing systems engineering artifacts, issue trackers, simulation repositories, and test management tools can then be ingested through automated pipelines, allowing the knowledge base to evolve continuously.

Furthermore, a knowledge-driven infrastructure enables organization-specific customization, allowing the same simulation-testing pipeline to adapt to different operational environments, risk priorities, validation objectives, and regulatory contexts. 

%This flexibility supports reuse across organizations while preserving a common workflow, consistent validation processes, and traceability mechanisms.

\subsection{Scenario Generation}

\rev{The Scenario Generation component of the agentic layer responds to both \textbf{\textit{C1}} and \textbf{\textit{C2}}. To support traceability, it translates requirements, hazards, operational assumptions, prior incidents, and test objectives into structured scenarios while preserving links to these source artifacts. To support fidelity-aware validation, it uses knowledge of simulator capabilities, known limitations, and prior scenarios and their outcomes to generate targeted scenarios that reflect the available testing environment. The agent can also flag conditions that cannot be represented credibly and may require a higher-fidelity simulator, hardware-in-the-loop testing, or field testing. Because these information sources describe diverse system behaviors and validation intentions, the pipeline requires an intermediate representation that is understandable to human reviewers and actionable by downstream simulation tools.
}

% \begin{figure}[b!]
% \setlength{\fboxsep}{0pt}
%     \centering
%     \fbox{\includegraphics[width=\columnwidth]{figures/image4_cropped.png}}
%     \caption{Example from our BDD Scenario generation tool.}
%     \label{fig:bdd}
% \end{figure}

\begin{figure*}[th!]
    \centering
    \includegraphics[width=\linewidth]{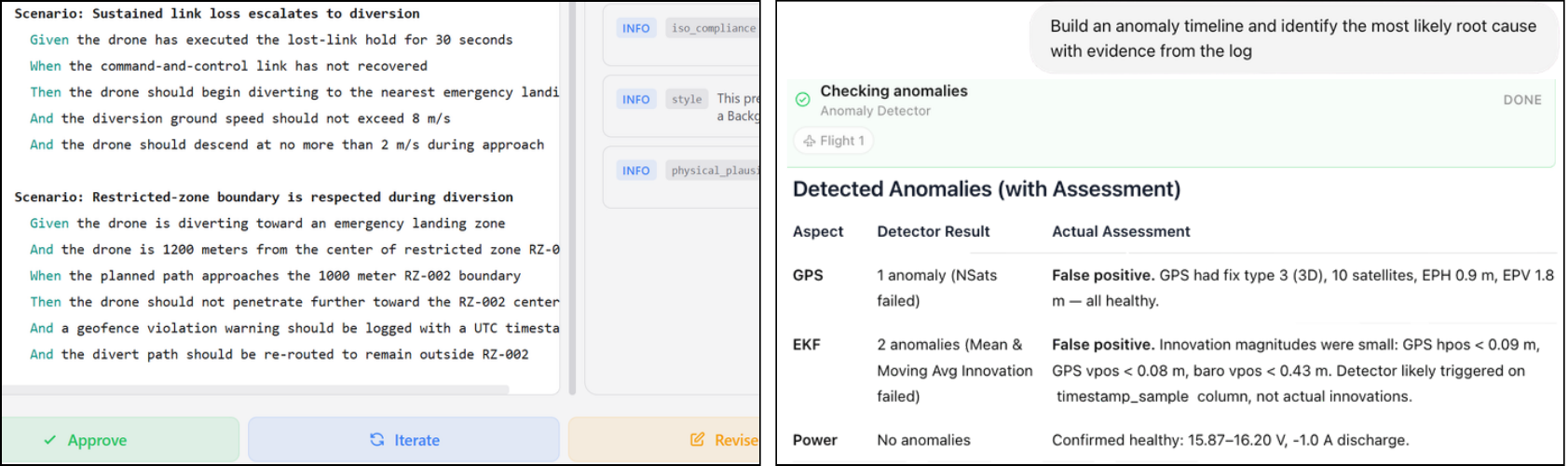}
    \caption{Examples of LLM agents for testing and analysis: a \emph{Scenario Agent} generating BDD scenarios (left) and a \emph{Data Analysis Agent} diagnosing a PX4 flight-log anomaly from telemetry evidence (right).}
    \label{fig:tools}
    \vspace{-0.7em}
\end{figure*}

BDD provides a promising foundation for addressing these requirements. BDD scenarios provide a readable bridge between requirements, expected behavior, and executable tests. A drone requirement can be expressed as a scenario with a \textit{Given} operational context, a \textit{When} condition or disturbance, and a \textit{Then} expected behavior~\cite{vierhauser2024scenario}. For example, an agent may retrieve a separation requirement, a wind-related hazard, an urban-flight regulation, and evidence from prior simulation failures. Based on this information, the agent can then propose a BDD scenario such as: \textit{Given} an autonomous drone is navigating through an urban corridor with intermittent GPS degradation, \textit{When} a crosswind disturbance pushes the drone toward a building facade, \textit{Then} the drone shall maintain the required separation distance and either recover its path or trigger a safe fallback behavior. 

The \rev{Scenario Agent} can then invoke scenario-construction tools (a prototype implementation is illustrated in Figure~\ref{fig:tools}) to refine the BDD scenario into simulator-ready artifacts. This can include, for example, environment parameters, weather conditions, vehicle models, mission scripts, sensor configurations, runtime monitors, and expected metrics. \rev{Further, the Scenario Validation Agent verifies whether each BDD specification accurately represents the intended scenario and, if not, provides feedback to the Scenario Agent to correct any errors. Once the scenarios have been generated and validated by the agents, human reviewers can provide additional feedback to refine them toward specific testing objectives.}

\subsection{Scenario Execution}
\rev{The Scenario Execution component of the agentic layer uses the same knowledge infrastructure to address \textbf{\textit{C2}}, fidelity-aware execution, and \textbf{\textit{C3}}, fragmented automation.} Simulation-based testing often involves a diverse set of tools, including scenario generators, simulators, flight controllers, middleware, loggers, runtime monitors, and visualization systems. In practice, developers often rely on custom scripts and orchestration logic to integrate these components into a proper validation workflow.
 Our interviews identified tool coordination and manual configuration activities as major sources of friction. Grounded in knowledge about the available toolchain and its constraints, LLM agents can help automate and streamline this process.

In the proposed pipeline, the \rev{Simulation Set-up Agent} uses the organizational knowledge base to understand the available simulation toolchain, including supported simulators, configuration templates, tool interfaces, and execution requirements. This enables the agent to automatically configure and launch simulation scenarios, coordinate data flows between tools, and collect the resulting artifacts. For example, if an organization uses PX4 SITL with Gazebo for flight-control testing, the agent can generate the required configurations and execute the scenario using that environment, while another organization using AirSim or Unreal Engine would trigger a different execution workflow. This reduces the developer workload associated with orchestrating scripts and tools. By adapting to specific toolchains, the agent reduces the manual effort associated with orchestrating scripts, configuring environments, and coordinating simulation components.

Another advantage of this approach is that the agent can automatically configure validation and monitoring mechanisms based on the requirements being tested. For a collision-avoidance requirement, it may enable obstacle-distance monitors, trajectory tracking, and controller-state logging; for a human-autonomy interaction requirement, it may collect operator actions, communication delays, and mission-completion metrics. As a result, the agent can ensure that the appropriate evidence is captured during execution so that results can be evaluated against the original requirement and used in downstream analysis.

\subsection{Scenario Analysis}

\rev{The Scenario Analysis component of the agentic layer primarily addresses \textbf{\textit{C3}} by coordinating analysis tools, while supporting \textbf{\textit{C1}} by converting simulation outputs into traceable validation evidence.} Simulation outputs, including, for example, flight logs, simulator traces, controller states, sensor streams, and runtime-monitor outputs, must be interpreted in the context of requirements and expected behavior.

In our previous work, we have successfully demonstrated that LLMs can identify sensor failures from data captured in drone logs~\cite{duvvuru2025llm}.
Building on these capabilities, we have developed a prototype of a tool-based analytics framework in which LLM agents orchestrate specialized tools for log processing, metric extraction, anomaly detection, and the execution of domain-specific analysis algorithms through Model Context Protocol (MCP) connections. A dedicated \rev{Data Analysis Agent} can analyze telemetry logs from a simulation run, compare the results with similar scenarios stored in the organizational knowledge base, and explain observed deviations. 

For example, if a drone violates a separation threshold during a wind-disturbance scenario, the agent could identify the relevant events, retrieve comparable historical cases, and generate traceable evidence to support further investigation. Figure~\ref{fig:tools} shows a screenshot of an early prototype. Over time, simulation logs, analysis results, and analyst feedback can be incorporated into the knowledge base, enabling increasingly effective RAG- and tool-based workflows. \rev{For example, the Scenario Agent can subsequently use these findings to generate targeted follow-up scenarios while preserving links to the originating requirement and execution run.} Furthermore, the resulting analysis reports can serve as structured evidence artifacts for safety assurance cases, providing traceable links between requirements, simulation scenarios, observed system behavior, and validation outcomes.

\subsection{Toward Enterprise-Customizable Testing}

The broader vision is that LLM-supported simulation testing should be configurable at the infrastructure level, not only at the prompt level. Developers and organizations should be able to define the artifacts that matter, the regulatory obligations that apply, the simulators they use, the metrics they trust, and the evidence required for sign-off. LLM agents can then operate within this context, using retrieval and tools to support scenario generation, simulation execution, and evidence analysis as connected validation activities.
Such an approach lays the foundation for a simulation-testing framework to be adapted to different operational environments, risk profiles, development processes, and regulatory domains while preserving traceability and consistency across the validation workflow. Rather than encoding organizational knowledge in prompts alone, the proposed infrastructure embeds this knowledge directly into the testing workflow as a shared source of information that can be maintained, updated and extended as needed.

\section{Future Prospects in Autonomous Systems Validation}\vspace{1em}
\label{sec:future}

The challenges identified in our interview study, weak traceability, fidelity limitations, and fragmented automation, are not unique to autonomous drone systems. Similar issues can be observed in other autonomous systems domains, motivating future research in this area.
Based on these challenges and the opportunities highlighted by the proposed architecture, we identify several future research directions for advancing simulation-based validation of autonomous systems.

\textbf{Knowledge-grounded Testing.} Future work should focus on making LLM testing pipelines reusable across safety-critical autonomous systems. Although our current work focuses on drones~\cite{duvvuru2025llm}, the same architecture can support other domains in which requirements are validated through simulation. For autonomous driving, this means connecting agents to simulators such as CARLA, along with road-network models, traffic rules, incident reports, and driving-scenario libraries. For marine and underwater systems, the knowledge base must capture constraints such as communication delays, localization uncertainty, currents, limited visibility, and mission-endurance considerations. The goal is a reusable validation architecture in which domain knowledge, simulators, metrics, and evidence artifacts can be adapted to the target system and its operating environment.

\textbf{Tool Standardization.} Current validation workflows are often tightly coupled to specific autopilots, simulators, and log/telemetry formats. PX4-focused analysis tools, for example, may not directly support ArduPilot, despite sharing similar requirements for telemetry analysis, failure detection, metric extraction, and evidence reporting. As a result, developers and organizations frequently duplicate effort when adapting validation workflows across toolchains.
Future research should investigate common interfaces and standards for scenario representation, simulation execution, telemetry processing, monitor specification, and validation reports. This would greatly improve interoperability among tools, reduce duplicated integration effort, and allow testing knowledge to transfer across platforms and domains.

\textbf{Curated Drone Validation Benchmarks and Datasets.} A third priority is the development of curated benchmarks for drone validation. Compared with autonomous driving, which benefits from several established datasets and benchmark suites, the drone community lacks widely adopted datasets and benchmarks comprising representative missions, failure cases, telemetry logs, environmental disturbances, and safety-relevant scenarios. Such benchmarks and datasets would enable more rigorous and reproducible evaluation of LLM-assisted testing approaches. For example, they could support assessment of scenario-generation quality, log-analysis accuracy, coverage of operational risks, and usefulness of generated evidence. In addition, shared benchmarks would facilitate broader comparison across tools, organizations, and research efforts.

\textbf{Industrial Evaluation and Adoption.} Finally, future research should evaluate the practical value of LLM-assisted validation workflows in realistic engineering settings. The key question is whether LLM-driven workflows can reduce validation effort, improve traceability, expand scenario coverage, and produce evidence that engineers consider trustworthy and actionable. These studies should, however, extend beyond pure technical performance and also account for deployment cost, computational overhead, human supervision requirements, and verification of generated outputs. Longitudinal studies and industrial case studies will be particularly important for understanding how LLM-assisted workflows integrate into existing development processes and to what extent they provide measurable benefits for testing, validation, and safety assurance in practice.

% \ankit{practical applicability}
% \ankit{linking to other domains - CARLA}
% \ankit{Px4 Review - more genral software}
% \ankit{Lack of benchmark datasets - not much for drones}

% \mv{I think we need 3-4 catych take aways for practitioners..}
% \mv{maybe 1: towards a similar standard like carla stories/scenarios in automotive.}

% \mv{ 2: unified tooling that is easier to use than px4 review... - AI supported}

% \mv{3: curated benchmarks/datasets for scenarios/missions}

\section{Conclusion}
\vspace{1em}

Simulation-based testing is becoming essential for validating autonomous drones, and our study with practitioners indicates that current simulation testing workflows in both academia and industry remain fragmented, highly manual, and only loosely connected to requirements, test evidence, and certification needs. To address these challenges, \rev{we present a practitioner-informed architectural vision in which specialized LLM agents integrate BDD-based specifications and interact through a shared organizational knowledge base. This architecture aims to coordinate scenario generation, simulation execution, results analysis, and traceability management within a systematic and repeatable validation workflow. Our early prototypes demonstrate the feasibility of selected agent capabilities, while implementing and validating the complete end-to-end architecture remains future work}. While our current work centers on autonomous drones, the proposed architecture is broadly applicable to safety-critical autonomous systems that require evidence-driven validation before deployment.

\renewcommand{\refname}{References}
\bibliographystyle{IEEEtran}
\bibliography{refs}

\end{document}